\pdfoutput=1
\documentclass[letterpaper]{article} 
\usepackage{aaai2027}  
\usepackage[hyphens]{url}  
\usepackage{graphicx} 
\usepackage{natbib}  
\usepackage{caption} 
\usepackage{amsmath}
\usepackage{amssymb}
\usepackage{amsthm}
\usepackage{algorithm}
\usepackage{algorithmic}
\usepackage{array}
\usepackage{booktabs}
\usepackage{pifont}
\usepackage{tabularx}
\usepackage[table]{xcolor}

\definecolor{HeadG}{gray}{0.92}
\definecolor{RowAlt}{gray}{0.97}
\definecolor{C10Band}{RGB}{240,247,255}
\definecolor{C100Band}{RGB}{255,247,239}
\definecolor{OursG}{RGB}{232,255,240}
\definecolor{ckGreen}{RGB}{0,135,60}
\definecolor{xRed}{RGB}{200,40,40}
\definecolor{xPurple}{RGB}{120,70,200}
\definecolor{xBrown}{RGB}{140,90,40}

\newtheorem{assumption}{Assumption}
\newtheorem{lemma}{Lemma}
\newtheorem{theorem}{Theorem}

\newcommand{\Range}{\operatorname{Range}}
\newcommand{\MMD}{\operatorname{MMD}}

\title{NOVA: Neural Observation for Informative--Redundant View Auditing in Learning with Noisy Labels}
\author{
Ruiyi Su\textsuperscript{\rm 1},
Yuanzhuo Xu\textsuperscript{\rm 2},
Pengfei Sun\textsuperscript{\rm 1},
Liwei Jing\textsuperscript{\rm 1},\\
Kejiang Xiao\textsuperscript{\rm 2},
Steve Drew\textsuperscript{\rm 3},
Xiaoguang Niu\textsuperscript{\rm 1}\corresponding
}
\affiliations{
\textsuperscript{\rm 1}School of Computer Science, Wuhan University, China\\
\textsuperscript{\rm 2}Faculty of Artificial Intelligence in Education,
Central China Normal University, Wuhan, Hubei, China\\
\textsuperscript{\rm 3}Department of Electrical and Software Engineering,
University of Calgary, Canada\\
ruiyisu@whu.edu.cn,
yuanzhuo.xu@ccnu.edu.cn,
sunpengfei@whu.edu.cn,
jingliwei@whu.edu.cn,\\
xiaokj@ccnu.edu.cn,
steve.drew@ucalgary.ca,
xgniu@whu.edu.cn
}

\begin{document}

\maketitle

\begin{abstract}
Learning with noisy labels (LNL) aims to recover clean-label patterns from corrupted supervision, and it largely relies on the early-learning effect, where deep networks tend to fit clean and simple patterns before gradually memorizing noise. However, existing methods mainly exploit the early-learning effect at the classifier output (e.g., loss/confidence) or the feature representation layer, while overlooking the rest of the network's ability to distinguish clean data from noisy data. Motivated by this limitation, we propose NOVA, a neuron-centric framework that audits the early-learning effect at the neuron/channel granularity. To efficiently extract early-learning information across the entire network, NOVA extends neuron-importance propagation to noisy supervision and derives a conditional upper bound on the approximation error induced by noisy-label importance estimation under fixed layer-wise neuron budgets. Moreover, we introduce a hierarchical monotone dynamic programming strategy to allocate layer-wise selection quotas, enabling robust sample discrimination from informative neurons and redundant neurons. 
Extensive experiments show that NOVA selects more clean samples and improves accuracy, demonstrating its ability to effectively mine implicit early-learning effects in deep networks.
\end{abstract}

\begin{links}
\textit{Accepted at AAAI-27. See p.~\pageref{app:technical} for the technical appendix.}
\link{Code}{https://github.com/OrionM42M31/NOVA}
\end{links}

\section{Introduction}

Learning with noisy labels (LNL) targets the practical setting where annotations are corrupted and only noisy labels are observable~\cite{natarajan2013learning}. The goal is to approach the performance of training with clean labels while maintaining robustness under label noise. A large body of LNL research is motivated by the early-learning phenomenon: deep neural networks tend to fit clean examples and simple patterns before gradually memorizing noise~\cite{arpit2017closer,Liu2020,xia2021cdr}. This observation has become a cornerstone for designing sample-selection and label-correction strategies, making it crucial to exploit early learning effectively~\cite{Li2020dividemix,li2023disc}.

Existing approaches leverage early learning mainly in two ways. Small-loss / high-confidence selection relies on signals manifested at the classifier end of the network (e.g., training loss or prediction confidence)~\cite{Li2020dividemix,karim2022unicon,li2023disc}. Under high noise rates, however, the same classifier outputs are used both to define the training loss and to decide which samples to trust, which easily amplifies confirmation bias~\cite{chen2023two}. As a consequence, hard samples with complex features yet accurate labels are prone to be discarded or under-trained~\cite{ijcai2023p494}. Dual-network or multi-view methods mitigate this issue by using multiple models/views to extract complementary cues for identifying clean samples~\cite{Malach2017,Han2018,jocor}. Yet, in essence, they still primarily depend on classifier-layer information, overlook how internal network components respond differently to clean versus noisy data, and often rely on stochastic differences induced by independent random initializations.

\begin{figure}[t]
  \centering
  \includegraphics[width=\columnwidth]{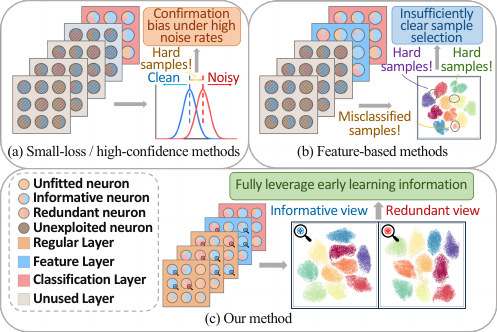}
  \caption{Motivation and comparison with existing methods. 
}
  \label{fig:motivation}
\end{figure}

A natural way to better leverage early learning while reducing confirmation bias is to incorporate internal representations beyond the classifier output, such as the feature representation layer (FRL). We refer to this line as feature-based LNL: representation-level cues can cross-validate classifier-layer signals, providing finer-grained evidence for clean/noisy separation within a single network~\cite{fengssr,kimLSL2024a,ncr2022b,li2022nce}. However, feature-based methods still do not fully exploit the information left by the early-learning effect. As illustrated in Fig.~\ref{fig:motivation}, this can cause the network to misclassify a subset of samples. More broadly, prior work suggests that effective LNL hinges on two fundamental questions: whether we use information completely and whether we use information effectively. These questions further expose two challenges:

\begin{itemize}
    \item \textbf{Challenge 1 (completeness under budget).} While one may attempt to exploit signals from all layers to maximize the benefit of early learning, naively doing so leads to prohibitive time/space costs and risks burying useful signals under abundant irrelevant features. How can we utilize early-learning-induced information as completely as possible under a practical computational budget?
    \item \textbf{Challenge 2 (multi-view generation to curb bias).} The FRL view and the loss/confidence view differ in granularity, and their complementarity can reduce confirmation bias. Can we generalize this idea to construct more effective views from early-learning behavior, thereby further suppressing confirmation bias?
\end{itemize}

To tackle both challenges, we propose \textbf{NOVA}, a novel framework that performs \textbf{N}eural \textbf{O}bservation to compute two complementary \textbf{V}iews, and leverages this \textbf{A}udit signal to select clean samples, thereby exploiting early-learning effects more comprehensively and efficiently while providing sufficient perspectives to mitigate confirmation bias. Concretely, we first design scoring functions on feature-layer neurons to quantify their importance and information content, and then propagate these scores to every neuron in the network. We further derive a conditional upper bound on the approximation error induced by noisy-label importance estimation under a fixed layer-wise budget. Based on the resulting neuron-wise scores, NOVA extracts informative neurons that dominantly capture clean-fitting behavior in early training to form View~1, and redundant neurons with weaker contributions to clean-pattern fitting to form View~2. This yields network-wide utilization of early-learning information under a practical computational budget, addressing Challenge~1. Finally, NOVA couples each neuron view with the model's confidence view and alternates between views when filtering clean samples, enabling complementary verification and mitigating confirmation bias to address Challenge~2. We further analyze the synergy between the two views. Our main contributions are summarized as follows:

\begin{itemize}
    \item \textbf{Neuron-centric LNL framework.} We advance LNL from sample selection that relies only on outputs/representations to neuron-/channel-level auditing, and propose a complete neuron-centric framework, NOVA, to better exploit the early-learning effect and mitigate confirmation bias.
    \item \textbf{Robust neuron importance propagation under noise.} Leveraging high-confidence labels, we construct importance scores that characterize the early-learning effect in noisy settings, and theoretically establish the reliability of the proposed propagation scheme.
    \item \textbf{Dual-view sample filtering.} We introduce a hierarchical monotone DP strategy for allocating layer-wise quotas, enabling robust sample discrimination under two complementary views: informative neurons and redundant neurons.
    \item \textbf{Comprehensive experiments under diverse noise settings.} We conduct extensive experiments on both synthetic and real-world datasets across a wide range of noise rates and noise types, validating the effectiveness of the NOVA framework.
\end{itemize}

\section{Related Work}
\noindent\textbf{Classic LNL.}
The existence of the early-learning effect makes it possible to recover clean data under label noise, which has motivated a diverse set of LNL approaches. Prior work~\cite{li2023disc,arpit2017closer,Li2020dividemix,ijcai2023p494,karim2022unicon,RML,ijcai2025p568} seeks to separate clean and noisy samples using distributional differences observed at the network output, such as confidence gaps or loss discrepancies. However, relying on a single view often amplifies confirmation bias. To mitigate this issue, another line of work~\cite{Malach2017,Han2018,jocor} employs two networks to mutually correct each other, leveraging the diversity introduced by different random initializations. While this can reduce confirmation bias, the final performance may be overly sensitive to initialization randomness, and it does not fully explore additional manifestations of early learning within a single network. More recently, feature-based methods~\cite{fengssr,kimLSL2024a,zhangRankMatchFosteringConfidence2023,ncr2022b,li2022nce,li2022selective} incorporate information from the FRL to refine sample selection, essentially exploiting the early-learning footprints at the FRL and introducing more effective cues. These methods substantially improve over the previous two lines. Nevertheless, their extraction of early-learning signals is still largely confined to the last one or two layers. This calls for a unified framework that can more completely harvest early-learning cues throughout the entire network and provide richer, complementary views for reliable sample selection.

\noindent\textbf{Neuron-related LNL.}
In recent years, a small body of work has explored neuron-level mechanisms to enhance robustness under label noise. CDR~\cite{xia2021cdr} suppresses updates of low-weight neurons, making them less prone to fitting noise. DRP~\cite{jin2026drp} directly prunes redundant neurons to prevent memorization of complex patterns. While these methods improve robustness to some extent, they may also risk interfering with neurons that contribute to fitting clean samples.

\section{Preliminaries}

\begin{figure*}[htbp]
  \centering
  \includegraphics[width=\textwidth]{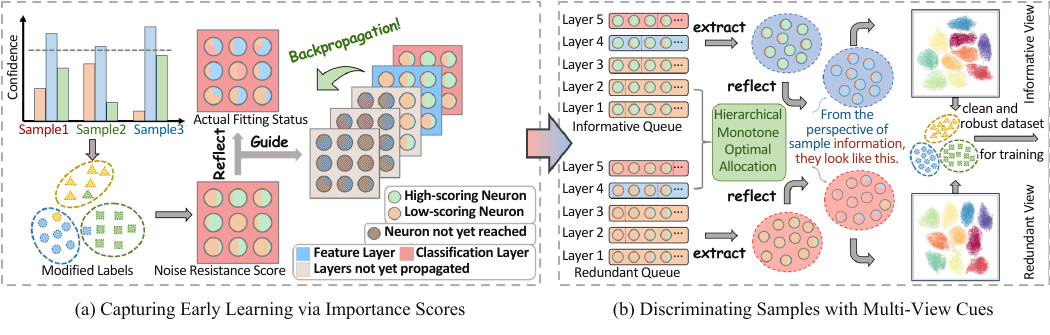}
  \caption{Overview of the NOVA framework. (a) Noise-robust importance scores ensure that the selected neurons effectively capture network-wide information from the early-learning effect. (b) Using two complementary views, informative neurons and redundant neurons, yields a cleaner and more robust set of selected samples.
}
  \label{fig:method}
\end{figure*}

In this section, we introduce the standard formulation of learning with noisy labels and review neuron-importance propagation as a basic tool for obtaining layer-wise neuron importance from a representation-level signal. 

\noindent\textbf{Learning with Noisy Labels.}
Let \(\mathcal{D}=\{(x_i,\tilde{y}_i)\}_{i=1}^{N}\) be a dataset of \(N\) samples, where \(x_i\in\mathbb{R}^{d_0}\) is the input and \(\tilde{y}_i\in\{1,2,\dots,C\}\) is a potentially noisy label. Each sample has an unknown clean label \(y_i\in\{1,2,\dots,C\}\), and label corruption may cause \(\tilde{y}_i\neq y_i\).

We consider a deep network consisting of \(L\) successive layers followed by a classification head \(g:\mathbb{R}^{d_L}\rightarrow\mathbb{R}^{C}\). Let \(F^{(0)}(x)=x\), and define the forward mapping recursively as
\begin{equation}
F^{(l)}(x)=f^{(l)}\!\left(F^{(l-1)}(x)\right),\qquad l=1,\dots,L,
\end{equation}
where \(f^{(l)}(\cdot)\) denotes the mapping implemented by the \(l\)-th layer. We call \(F^{(l)}(x)\) the layer-\(l\) representation and specifically refer to the final representation \(F^{(L)}(x)\) as the feature representation layer (FRL).

Training minimizes the empirical cross-entropy loss over noisy labels:
\begin{equation}
\mathcal{L}
=\frac{1}{N}\sum_{i=1}^{N}\ell_{\mathrm{ce}}\!\left(g\!\left(F^{(L)}(x_i)\right),\tilde{y}_i\right).
\end{equation}

\noindent\textbf{Neuron Importance Propagation.}
Neuron Importance Score Propagation (NISP)~\cite{yu2018nisp} shows that neuron importance defined at a deep representation (e.g., the FRL) can be propagated backward to obtain layer-wise importance, enabling network-wide neuron scoring with controlled approximation.

Let \(G^{(l_1,l_2)}\) denote the sub-network from layer \(l_1\) to layer \(l_2\),
\begin{equation}
G^{(l_1,l_2)} = f^{(l_2)} \circ f^{(l_2-1)} \circ \cdots \circ f^{(l_1)},
\end{equation}
where \(\circ\) denotes function composition. Consider removing neurons in layer \(l\) via a binary mask \(\mathbf{s}_l\in\{0,1\}^{d_l}\). For each sample \(x^{(m)}\), define the induced deviation at the FRL as
\begin{equation}
\boldsymbol{\Delta}^{(m)}_{l}(\mathbf{s}_l)
=
\Big|
G^{(l+1,L)}(\mathbf{x}^{(m)}_{l})
-
G^{(l+1,L)}(\mathbf{s}_{l}\odot \mathbf{x}^{(m)}_{l})
\Big|,
\end{equation}
where \(\mathbf{x}^{(m)}_{l}\) is the layer-\(l\) activation and \(\odot\) denotes element-wise masking. NISP bounds the effect of removal through an upper bound of the form
\begin{equation}
\sum_{m=1}^{N}
\Big\langle \mathbf{r}_{L},\, \boldsymbol{\Delta}^{(m)}_{l}(\mathbf{s}_l)\Big\rangle
\ \le\
C_0\Big\langle \mathbf{1}-\mathbf{s}_{l},\, \mathbf{r}_{l}\Big\rangle,
\end{equation}
where \(\mathbf{r}_{L}\) is the FRL importance vector under clean-label supervision (defined later), \(C_0>0\) is the constant in the NISP upper bound, and \(\mathbf{r}_l\) is the layer-\(l\) importance obtained by back-propagation. In particular, letting \(\mathbf{W}^{(k)}\) be the weight matrix of layer \(f^{(k)}\) and \(|\cdot|\) denote element-wise absolute value, the propagated importance satisfies
\begin{equation}
\mathbf{r}_{k}=|\mathbf{W}^{(k+1)}|^{\top}\mathbf{r}_{k+1}.
\end{equation}
For convolutional layers, NNIP applies transposed convolution with the absolute kernel; for residual blocks, it sums residual and shortcut paths and spatially averages each channel map. See the technical appendix for details.

\noindent\textbf{Propagating under Noisy Supervision.}
In LNL, the clean-label FRL importance \(\mathbf{r}_L\) is not directly accessible because only noisy labels \(\tilde{y}_i\) are observed. Directly constructing \(\tilde{\mathbf{r}}_L\) from \(\tilde{y}_i\) may introduce substantial bias and thus undermine the reliability of the propagated importance. Moreover, the original propagation result mainly provides within-layer relative ranking, whereas our setting further requires handling cross-layer incomparability and allocating a global selection budget across layers.

To make propagation reliable under noisy supervision, NNIP approximates supervision using modified labels. For a network \(F^{(L)}\) with a classification head \(g\), define
\begin{equation}
\mathbf{p}_i=\mathrm{softmax}\!\left(g\!\left(F^{(L)}(x_i)\right)\right),
\end{equation}
and the modified label \(\hat{y}_i\) for \((x_i,\tilde{y}_i)\) as
\begin{equation}
\hat{y}_i=
\begin{cases}
\arg\max_{c}\ \mathbf{p}_i(c), & \max_{c}\ \mathbf{p}_i(c)\ge \tau,\\
\tilde{y}_i, & \text{otherwise}.
\end{cases}
\end{equation}
Following common practice in prior LNL studies, we set \(\tau=0.8\). Building on these modified labels, NNIP derives a noise-robust approximation of the FRL importance and establishes explicit error control for the propagated scores.

\begin{figure*}[htbp]
\centering
\parbox[t]{0.24\textwidth}{%
  \centering
  \includegraphics[width=\linewidth]{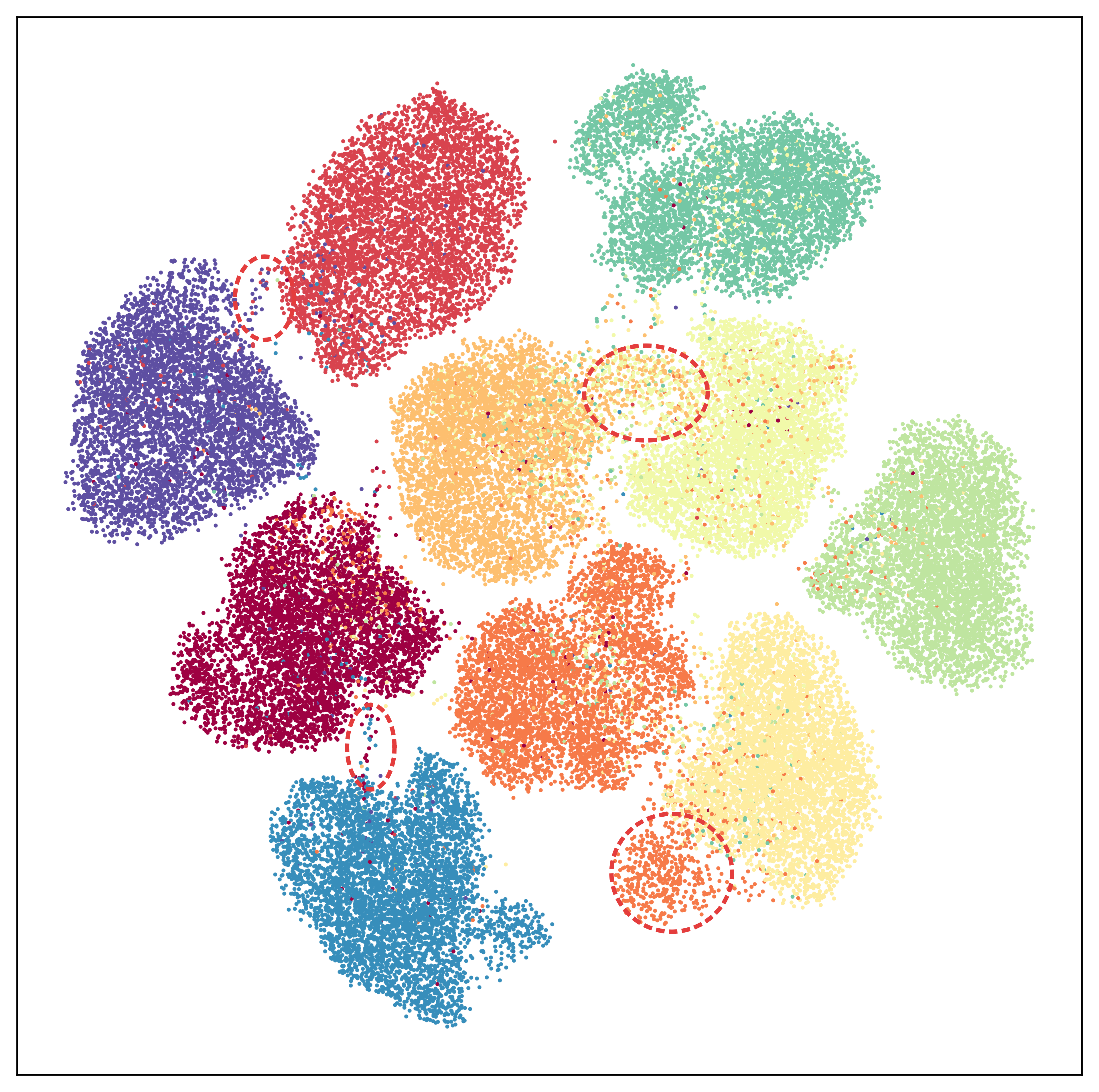}\par
  \small (a) FRL View\par
}\hfill
\parbox[t]{0.24\textwidth}{%
  \centering
  \includegraphics[width=\linewidth]{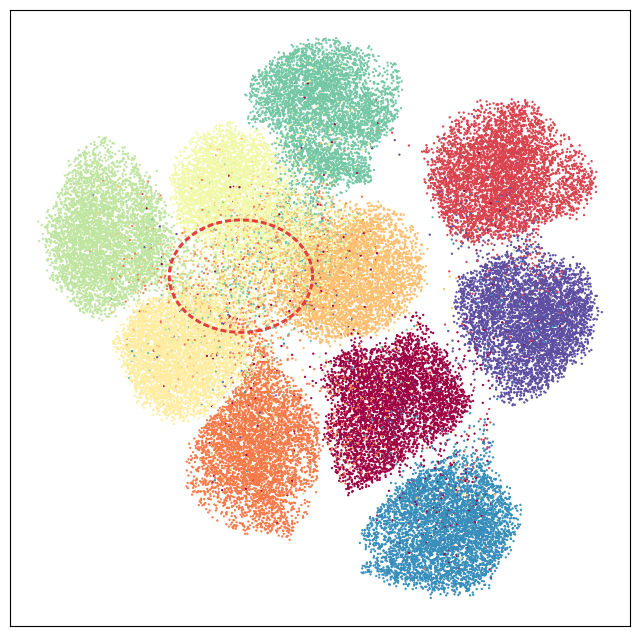}\par
  \small (b) Random View\par
}\hfill
\parbox[t]{0.24\textwidth}{%
  \centering
  \includegraphics[width=\linewidth]{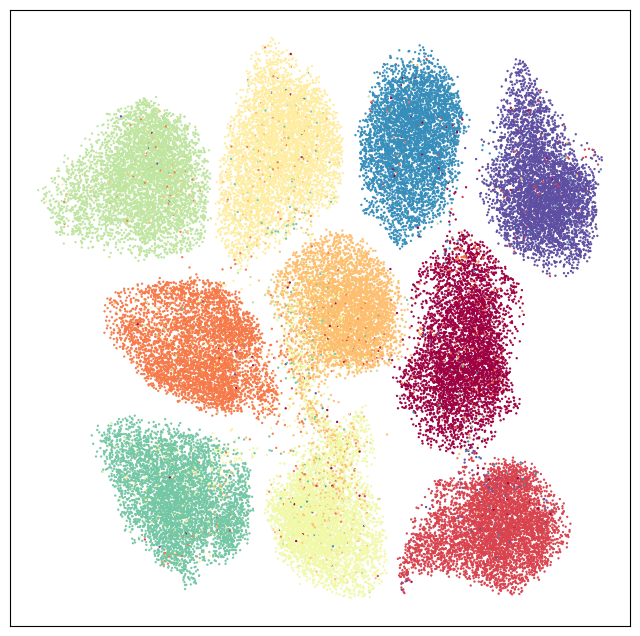}\par
  \small (c) NOVA's Informative View\par
}\hfill
\parbox[t]{0.24\textwidth}{%
  \centering
  \includegraphics[width=\linewidth]{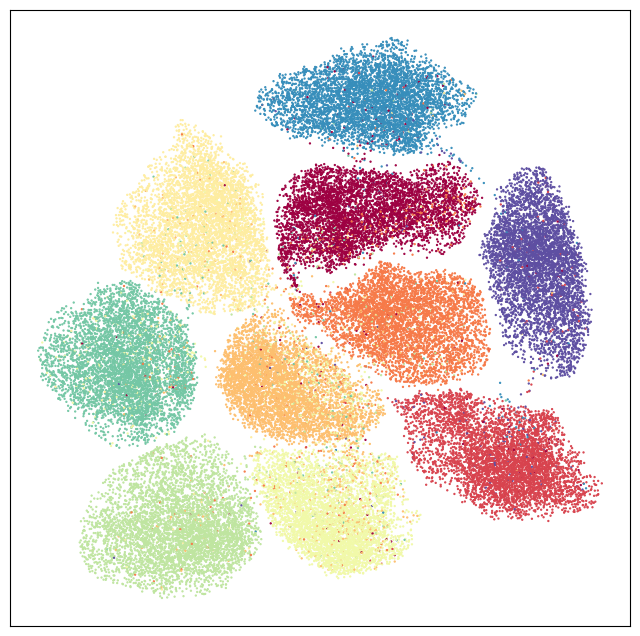}\par
  \small (d) NOVA's Redundant View\par
}
\caption{Visualizing the sample-discrimination capability of four views. Within each view, samples from the same class are shown in the same color. The colors correspond to clean ground-truth labels, while training is performed with noisy labels. Experiments are conducted on CIFAR-10 under 90\% symmetric noise. Red circles highlight misclustered sample groups. (a) and (b) show the feature-based FRL view and a random-neuron view, respectively. (c) and (d) show NOVA's informative-neuron view and redundant-neuron view, respectively.}
\label{fig:feature}
\end{figure*}

\section{Method}
Fig.~\ref{fig:method} illustrates NOVA. It combines a Fisher-style class-separability score, mutual information, and activation dispersion into FRL importance, then propagates the scores network-wide via NNIP with little overhead. The propagated scores yield complementary informative- and redundant-neuron views for sample filtering; the model is trained on the selected clean samples. Pseudocode is provided in the appendix, and the code is publicly available at \mbox{\url{https://github.com/OrionM42M31/NOVA}}.

\subsection{Capturing Early Learning via Importance Scores}

Most LNL methods exploit early-learning cues only at the classifier output or the FRL. We instead seek a network-wide mechanism under a reasonable budget. NOVA assigns an importance indicator to neurons and selects informative neuron groups efficiently.

\noindent\textbf{Calculating indicators.}
Before propagation, we compute an FRL-level importance vector \(\hat{\mathbf{r}}_L\) using modified labels \(\hat{y}_i\). The score combines three components: inter-class separability, label dependence, and an unsupervised prior.

We measure inter-class separability using a Fisher-style ratio (not Fisher information):
\begin{equation}
F_i
=\frac{\sum_{c}\big(\mu_{i,c}-\mu_i\big)^2}{\sigma_i^{2}+\varepsilon},
\end{equation}
where \(\mu_{i,c}\) and \(\mu_i\) are neuron \(i\)'s class-wise and global means over the scoring set, and \(\varepsilon>0\) ensures numerical stability.

The score should reflect the overall statistical dependence between neuron activations and labels, favoring stable predictive structure under noise. While conditional mutual information is a natural choice, it is often too expensive to compute during training. Since the FRL is deep in the network and information is distributed across many interchangeable units, higher-order interaction terms tend to be small~\cite{nanda2023diffused,cogswell2016decov}; we therefore approximate it with mutual information:
\begin{equation}
I_i=I(Z_i;\hat{Y})
=\sum_{y}\int p(z_i,y)\,\log\frac{p(z_i,y)}{p(z_i)\,p(y)}\,dz_i,
\end{equation}
where \(Z_i\) denotes the random variable corresponding to the \(i\)-th FRL neuron, and \(\hat{Y}\) denotes the modified-label random variable over all classes. 
In practice, we estimate \(I(Z_i;\hat{Y})\) using a $k$-nearest-neighbor-based nonparametric mutual information estimator.

Finally, \(\hat{\mathbf{r}}_L\) should include a label-agnostic unsupervised prior to penalize near-constant neurons and introduce additional robustness under noise:
\begin{equation}
\sigma_i
=\sqrt{\frac{1}{M}\sum_{j=1}^{M}\big(z_{i,j}-\mu_i\big)^2},
\end{equation}
where \(M\) is the number of samples in the scoring set and \(z_{i,j}\) is neuron \(i\)'s response on scoring sample \(j\); thus \(\sigma_i\) is the population standard deviation used by our estimator.

We min--max normalize the three component vectors separately, combine them, and normalize the result again:
\begin{equation}
\hat{r}_{L,i}=\mathcal{N}\!\left(
\mathcal{N}(\mathbf F)+\alpha\mathcal{N}(\mathbf I)
+\beta\mathcal{N}(\boldsymbol{\sigma})
\right)_i.
\end{equation}

Here \(\mathcal N\) denotes min--max normalization across neurons. We use \((\alpha,\beta)=(1,0.5)\), equivalent to normalized component weights \((0.4,0.4,0.2)\); sensitivity results are in the appendix.

\noindent\textbf{Propagating scores.}
After obtaining \(\hat{\mathbf{r}}_L\), NNIP propagates it through the network to enable network-wide neuron selection.

The theoretical result applies to fixed layer-wise neuron budgets and characterizes the approximation error of the propagated importance scores. The hierarchical cross-layer allocation, dual-view construction, and subsequent clean-sample filtering are algorithmic components whose effectiveness is evaluated empirically.

NNIP is noise-robust for propagation, and the propagated scores can reliably identify neuron subsets for sample filtering. Empirically, we evaluate the class-separation ability of neuron subsets under noisy supervision by comparing NOVA's two views with two references: a random-neuron view and the FRL view used by feature-based methods. As shown in Fig.~\ref{fig:feature}, the random-neuron view fails to separate classes, and the FRL view exhibits misclustered samples and a bridging region between classes. In contrast, NOVA's two views may still contain a small number of bridging samples but do not form misclustered groups. These results support the effectiveness and noise robustness of NNIP and its propagation procedure.

For large-scale datasets, the appendix presents proofs and two faster variants with only minor accuracy drops.

\subsection{Discriminating Samples with Multi-View Cues}


NNIP's importance estimation and propagation justify selecting neuron subsets with fixed per-layer quotas, but two challenges remain: allocating selections across layers and ensuring diverse neuron-group views. Both affect subset quality and can hinder clean-sample discrimination. We discuss these challenges in turn and present NOVA's solutions.

\noindent\textbf{Hierarchical Monotone Optimal Allocation.}
Although NNIP enables noise-robust propagation, the resulting scores are not directly comparable across layers due to architectural differences and layer-wise learning dynamics. Computing truly global importance for all neurons is prohibitively expensive, and layer-agnostic selection is unreliable, especially early in training when shallow layers have not yet captured clean patterns. This motivates an explicit cross-layer prioritization rule.

We propose a hierarchical monotone optimal allocation strategy. Since global importance is infeasible to compute, we start from the per-layer NNIP scores and reduce cross-layer scale mismatch by within-layer normalization. For the \(i\)-th neuron in layer \(l\), we define
\begin{equation}
r'_{l,i}=\frac{r_{l,i}}{\max_{u\in \mathcal{S}^{\mathrm{all}}_l} r_{l,u}},
\label{eq:layer_norm}
\end{equation}
where \(\mathcal{S}^{\mathrm{all}}_l\) denotes all neurons in layer \(l\). We treat \(r'_{l,i}\) as an approximation to a globally comparable score.

To reflect layer-wise learning stages, we enforce a monotone allocation across layers: for two layers \(l_i\) and \(l_j\), if \(l_i<l_j\), then
\begin{equation}
|S_i|\le |S_j|,
\label{eq:mono_alloc}
\end{equation}
where \(S_i\) and \(S_j\) are selected subsets from layers \(l_i\) and \(l_j\). Within each layer, selected \(u\in S_i^m\) and unselected \(v\notin S_i^m\) satisfy
\begin{equation}
s_m(r'_{i,u}-r'_{i,v})\ge0,\quad s_{\mathrm{inf}}=1,\ s_{\mathrm{red}}=-1.
\label{eq:within_layer_order}
\end{equation}

Together, these constraints ensure that selection respects within-layer importance and cross-layer learning progression, yielding neuron groups that better capture network-wide early-learning effects. Algorithmically, this can be formulated as a monotone dynamic programming (DP) selection problem: each layer maintains a priority queue of candidates, while a global priority queue performs DP state transitions by deciding, under the monotonicity constraint, which layer to allocate the next selection to.

\noindent\textbf{Selection under the Informative-Neuron View.}
NOVA performs selection with an alternating dual-view strategy. Using the DP allocation strategy above, we obtain an informative-neuron subset \(S_{\mathrm{inf}}\) that is biased toward early-learning clean-pattern fitting. For samples \(x_i\) and \(x_j\), we measure their similarity on \(S_{\mathrm{inf}}\) by cosine similarity:
\begin{equation}
d_{\mathrm{inf}}(x_i,x_j)
=
\frac{\langle f_{\mathrm{inf}}(x_i),\, f_{\mathrm{inf}}(x_j)\rangle}
{\|f_{\mathrm{inf}}(x_i)\|_2\,\|f_{\mathrm{inf}}(x_j)\|_2},
\label{eq:cos_inf}
\end{equation}
where \(f_{\mathrm{inf}}(x)\) stacks the activations of \(x\) on \(S_{\mathrm{inf}}\) in a fixed order.

For each sample \(x_i\), we collect its \(k_{\mathrm{sim}}\) nearest neighbors under \(d_{\mathrm{inf}}\):
\begin{equation}
\mathcal{N}^{\mathrm{inf}}_i
=
\operatorname{TopK}_{j\neq i}\Big(d_{\mathrm{inf}}(x_i,x_j),\,k_{\mathrm{sim}}\Big).
\label{eq:nhood_inf}
\end{equation}
We then construct an informative-view label by aggregating modified-label evidence from \(\mathcal{N}^{\mathrm{inf}}_i\). Let \(\hat{\mathbf{y}}_j=\mathrm{onehot}(\hat{y}_j)\). We compute
\begin{equation}
\bar{\mathbf{y}}^{\mathrm{inf}}_i
=
\frac{1}{|\mathcal{N}^{\mathrm{inf}}_i|}
\sum_{j\in \mathcal{N}^{\mathrm{inf}}_i}
\hat{\mathbf{y}}_j,
\qquad
y^{\mathrm{inf}}_i
=
\arg\max_{c}\ \bar{\mathbf{y}}^{\mathrm{inf}}_i(c).
\label{eq:y_inf}
\end{equation}

Finally, we split samples by checking the agreement between \(y^{\mathrm{inf}}_i\) and the modified label \(\hat{y}_i\):
\begin{equation}
x_i \in 
\begin{cases}
\mathcal{D}_c, & \text{if } y^{\mathrm{inf}}_i=\hat{y}_i,\\
\mathcal{D}_n, & \text{otherwise},
\end{cases}
\label{eq:dc_dn_split_case}
\end{equation}
where \(\mathcal{D}_c\) and \(\mathcal{D}_n\) denote the predicted clean and noisy sets. We train the model using only samples in \(\mathcal{D}_c\) to mitigate label noise.

NOVA subsumes feature-based selection as a special case: if \(S_{\mathrm{inf}}\) is restricted to the FRL, it reduces to a standard FRL-based method. By selecting informative neurons across the entire network, NOVA better exploits the network-wide footprints of the early-learning effect and yields more reliable sample selection.

\newcolumntype{Y}{>{\centering\arraybackslash}X}           
\newcolumntype{B}{>{\columncolor{C10Band}}Y}               
\newcolumntype{O}{>{\columncolor{C100Band}}Y}              
\newcolumntype{M}{>{\raggedright\arraybackslash}p{7.2cm}}  

\begin{table*}[t]
\centering
\setlength{\tabcolsep}{2.5pt}
\renewcommand{\arraystretch}{1}

\begin{tabularx}{\textwidth}{ M *{5}{B} *{4}{O}}
\toprule

\rowcolor{HeadG}
\textbf{Dataset} & \multicolumn{5}{c}{\textbf{CIFAR-10}} & \multicolumn{4}{c}{\textbf{CIFAR-100}} \\

\rowcolor{HeadG}
\textbf{Noise type} & \multicolumn{4}{c}{Sym.} & Asym. & \multicolumn{4}{c}{Sym.} \\

\rowcolor{HeadG}
\textbf{Noise ratio} & 20\% & 50\% & 80\% & 90\% & 40\% & 20\% & 50\% & 80\% & 90\% \\

\midrule

\rowcolors{1}{RowAlt}{white}

CE {\small\cite{yao2021instance}} & 86.8 & 79.4 & 62.9 & 42.7 & 85.0 & 62.0 & 46.7 & 19.9 & 10.1 \\
Co-teaching {\small\cite{Han2018}} & 89.5 & 85.7 & 67.4 & 47.9 & -- & 65.6 & 51.8 & 27.9 & 13.7 \\
F-correction {\small\cite{patrini2017making}} & 86.8 & 79.8 & 63.3 & 42.9 & 87.2 & 61.5 & 46.6 & 19.9 & 10.2 \\
PENCIL {\small\cite{yi2019probabilistic}} & 92.4 & 89.1 & 77.5 & 58.9 & 88.5 & 69.4 & 57.5 & 31.1 & 15.3 \\
DivideMix {\small\cite{Li2020dividemix}} & 96.1 & 94.6 & 93.2 & 76.0 & 93.4 & 77.3 & 74.6 & 60.2 & 31.5 \\
ELR {\small\cite{Liu2020}} & 95.8 & 94.8 & 93.3 & 78.7 & 93.0 & 77.6 & 73.6 & 60.8 & 33.4 \\
SSR {\small\cite{fengssr}} & 96.3 & 95.7 & 95.2 & 94.6 & 95.1 & 79.0 & 75.9 & 69.5 & 61.8 \\
NCE {\small\cite{li2022nce}} & 96.3 & 95.4 & 94.2 & 89.4 & \underline{95.2} & \textbf{81.8} & 76.6 & 65.3 & 41.6 \\
RankMatch {\small\cite{zhangRankMatchFosteringConfidence2023}} & 96.5 & 95.6 & 94.5 & 92.6 & 94.7 & 79.5 & \underline{77.9} & 67.6 & 50.6 \\
CLIP-Cleaner {\small\cite{feng2024clipcleaner}} & 96.1 & \underline{96.0} & \underline{95.4} & \underline{94.8} & 95.1 & 78.7 & 75.5 & \underline{70.3} & \underline{64.0} \\
DULC {\small\cite{xu2025dulc}} & \underline{96.6} & \underline{96.0} & 95.0 & 93.5 & \underline{95.2} & 79.4 & 76.4 & 67.7 & 52.8 \\
PLReMix {\small\cite{liu2025plremix}} & \underline{96.6} & 95.7 & 95.1 & 92.7 & 95.1 & 78.0 & 77.8 & 68.8 & 50.2 \\
CE+OGC {\small\cite{ye2025ogc}} & 91.8 & 85.2 & 43.8 & -- & -- & 71.4 & 67.6 & 28.7 & -- \\
CA-SAM {\small\cite{huang2025casam}} & 95.6 & -- & 85.9 & -- & 93.5 & 78.8 & -- & 55.7 & -- \\
NCSAM {\small\cite{xu2026ncsam}} & 94.5 & -- & 79.6 & -- & -- & 76.1 & -- & 39.0 & -- \\

\midrule

\textbf{NOVA (ours)} &
\cellcolor{OursG}\textbf{96.8} &
\cellcolor{OursG}\textbf{96.3} &
\cellcolor{OursG}\textbf{95.6} &
\cellcolor{OursG}\textbf{95.5} &
\cellcolor{OursG}\textbf{96.0} &
\cellcolor{OursG}\underline{80.5} &
\cellcolor{OursG}\textbf{78.3} &
\cellcolor{OursG}\textbf{72.2} &
\cellcolor{OursG}\textbf{66.0} \\
\bottomrule
\end{tabularx}

\rowcolors{1}{}{}

\caption{Test accuracy (\%) under different noise settings on CIFAR-10 and CIFAR-100.}
\label{cifar}
\end{table*}

\noindent\textbf{Alternating Selection with Dual Views.}
Deep networks contain many redundant neurons~\cite{Liu2017NetworkSlimming,Molchanov2019ImportanceEstimation}, which in LNL can become a major pathway for memorizing complex noisy patterns in later training. Existing approaches suppress~\cite{xia2021cdr} or prune~\cite{jin2026drp} such neurons, but they often rely on weight magnitude and may inadvertently impair clean-pattern fitting.

We instead use NNIP to identify redundant neurons as a complementary discrimination view. Our NNIP score measures how strongly a neuron contributes to fitting clean patterns; therefore, a lower score indicates a more redundant neuron with a weaker contribution to clean-pattern fitting. Concretely, we assign NNIP scores to all neurons and apply the same hierarchical monotone DP to select low-score neurons as the redundant-neuron subset \(S_{\mathrm{red}}\). Using the same neighbor-aggregation procedure as in the informative view, we construct a redundant-view label \(y^{\mathrm{red}}\). Replacing \(y^{\mathrm{inf}}\) with \(y^{\mathrm{red}}\) in Eq.~\eqref{eq:dc_dn_split_case} yields a complementary clean/noisy split. This view avoids heuristic weight-based criteria and does not modify the network, thereby preserving learned clean patterns. Together with the informative-neuron view, it increases view diversity, mitigates confirmation bias, and allows NOVA to alternate epoch by epoch between training on the two selected clean sets for improved robustness.

\section{Experiments}

\subsection{Experimental Setup}
\noindent\textbf{Synthetic datasets.}
We conduct experiments on CIFAR-10 and CIFAR-100~\cite{cifar} under multiple noise rates and noise types. The synthetic noise injection protocol follows prior work~\cite{fengssr,zhangRankMatchFosteringConfidence2023,Li2020dividemix}.

\noindent\textbf{Real-world datasets.}
We further evaluate NOVA on \mbox{WebVision}~\cite{li2017webvisiondatabasevisuallearning}, ILSVRC2012~\cite{Deng2009}, Animal-10N~\cite{song2019selfie}, and Clothing1M~\cite{clothing1m}, following prior dataset--architecture pairings~\cite{fengssr,kimLSL2024a}.

\noindent\textbf{Additional experiments.}
We compare NOVA with a representative feature-based baseline~\cite{fengssr} under 50\% and 90\% symmetric noise using TP and TN, which measure clean selected samples and correctly rejected noisy samples, respectively. We report raw values and their exponential moving averages (decay 0.99); hyperparameter sensitivity is provided in the appendix.

\newcolumntype{V}{>{\columncolor{C10Band}}Y}  
\newcolumntype{J}{>{\columncolor{C100Band}}Y}  
\newcolumntype{E}{>{\raggedright\arraybackslash}p{2.8cm}}

\begin{table}[tbp]
\centering
\setlength{\tabcolsep}{3.6pt}
\renewcommand{\arraystretch}{1}

\begin{tabularx}{0.9\linewidth}{E V V J J}
\toprule

\rowcolor{HeadG}
\textbf{Method} &
\multicolumn{2}{c}{\textbf{WebVision}} &
\multicolumn{2}{c}{\textbf{ILSVRC2012}} \\

\rowcolor{HeadG}
& \textbf{Top-1} & \textbf{Top-5} & \textbf{Top-1} & \textbf{Top-5} \\
\midrule

\rowcolors{1}{RowAlt}{white}

DivideMix & 77.32 & 91.64 & 75.20 & 90.84 \\
ELR & 77.78 & 91.68 & 70.29 & 89.76 \\
LSL & 81.40 & 93.00 & 77.00 & 91.84 \\
RankMatch & 79.91 & 93.61 & 77.39 & \underline{94.26} \\
SSR & 80.92 & 92.80 & 75.76 & 91.76 \\
UNICON & 77.60 & 93.44 & 75.29 & 93.72 \\
NCE & 79.50 & \underline{93.80} & 76.30 & 94.10 \\
CLIP-Cleaner & \underline{81.56} & 93.26 & \underline{77.80} & 92.08 \\
DULC & 79.90 & 93.70 & 76.90 & 93.90 \\
PLReMix & 81.49 & 93.79 & 77.75 & 93.08 \\
CE+OGC & 70.28 & -- & 67.40 & -- \\
\midrule

\rowcolor{OursG}
\textbf{NOVA (ours)} & \textbf{82.36} & \textbf{93.82} & \textbf{78.20} & \textbf{94.34} \\
\bottomrule
\end{tabularx}

\rowcolors{1}{}{}

\caption{Top-1 and Top-5 accuracy (\%) on WebVision and ILSVRC2012.}
\label{webvision}
\end{table}

\noindent\textbf{Baselines.}
For compactness, the tables report representative baselines including SELFIE, InstanceGM, SSR, UNICON, DISC, DivideMix, ELR, LSL, RankMatch, NCE, CLIP-Cleaner, DULC, PLReMix, CE+OGC, CA-SAM, NCSAM, PENCIL, and DLD~\cite{song2019selfie,Garg2023,fengssr,karim2022unicon,li2023disc,Li2020dividemix,Liu2020,kimLSL2024a,zhangRankMatchFosteringConfidence2023,li2022nce,feng2024clipcleaner,xu2025dulc,liu2025plremix,ye2025ogc,huang2025casam,xu2026ncsam,yi2019probabilistic,hou2025dld}. Unless otherwise stated, baseline numbers are taken from the cited works and NOVA results follow our evaluation protocol.

\newcolumntype{F}{>{\raggedright\arraybackslash}p{3.2cm}}

\begin{table}[tbp]
\centering
\setlength{\tabcolsep}{5.0pt}
\renewcommand{\arraystretch}{1}

\begin{tabularx}{0.8\linewidth}{F V}
\toprule
\rowcolor{HeadG}
\textbf{Method} & \textbf{Test Accuracy (\%)} \\
\midrule

\rowcolors{1}{RowAlt}{white}

CE & 79.4 \\
SELFIE & 81.3 \\
InstanceGM & 84.6 \\
SSR & \underline{88.5} \\
DISC & 87.3 \\
CA-SAM & 88.0 \\
NCSAM & 84.3 \\

\midrule

\cellcolor{OursG}\textbf{NOVA (ours)} & \cellcolor{OursG}\textbf{89.2} \\
\bottomrule
\end{tabularx}

\rowcolors{1}{}{}

\caption{Test accuracy (\%) on Animal-10N.}
\label{tab:accuracy_animal10n}
\end{table}

\subsection{Experimental Results}

\noindent\textbf{Synthetic datasets.}
As shown in Table~\ref{cifar}, NOVA achieves the highest accuracy in eight of nine settings, with especially large gains at 90\% noise. On CIFAR-100 with 20\% symmetric noise, NCE outperforms NOVA (81.8\% vs.\ 80.5\%). These results support dual-view clean-sample selection based on early-learning information.

\noindent\textbf{Real-world datasets.}
NOVA also consistently outperforms prior methods on the real-world benchmarks (Tables~\ref{webvision}--\ref{tab:accuracy_clothing1m}). In particular, it yields larger Top-1 improvements on WebVision and ILSVRC2012 than methods based on a single selection cue, indicating that NOVA more effectively leverages early-learning information to identify neuron subsets for sample filtering. These benchmarks use diverse backbones with different capacities, yet NOVA remains effective across architectures, suggesting that its neuron-level signal is not architecture-specific.

\begin{figure}[tbp]
\centering
\includegraphics[width=0.48\columnwidth]{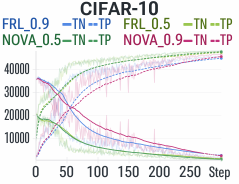}
\includegraphics[width=0.48\columnwidth]{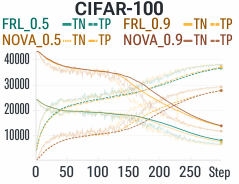}
\caption{Sample selection accuracy experiments on CIFAR.}
\label{fig:sample_selection}
\end{figure}

\noindent\textbf{Sample selection accuracy.}
As shown in Fig.~\ref{fig:sample_selection}, under both noise settings on CIFAR-10 and CIFAR-100, NOVA selects more clean samples than the feature-based baseline and, in most cases, discards more noisy samples correctly. This further supports that NOVA captures clean-data patterns more effectively.

\begin{table}[tb]
\centering
\setlength{\tabcolsep}{5.0pt}
\renewcommand{\arraystretch}{1}

\begin{tabularx}{0.8\linewidth}{F V}
\toprule
\rowcolor{HeadG}
\textbf{Method} & \textbf{Test Accuracy (\%)} \\
\midrule

\rowcolors{1}{RowAlt}{white}

CE & 69.2 \\
PENCIL & 73.5 \\
DivideMix & 74.8 \\
ELR & 74.4 \\
SSR & 74.8 \\
RankMatch & 75.2 \\
NCE & 75.3  \\
DULC & 75.1 \\
PLReMix & 74.9 \\
DLD & \underline{75.7} \\
\midrule

\cellcolor{OursG}\textbf{NOVA (ours)} & \cellcolor{OursG}\textbf{75.8} \\
\bottomrule
\end{tabularx}

\rowcolors{1}{}{}

\caption{Test accuracy (\%) on Clothing1M.}
\label{tab:accuracy_clothing1m}
\end{table}

\subsection{Ablation Study}
To verify the contribution of each component in NOVA, we conduct the ablation study in Table~\ref{ablation_study}, which isolates NNIP, dual views, and hierarchical monotone DP.

\noindent\textbf{NNIP.}
This component corresponds to our noisy-label neuron importance propagation module. When disabled (\(\times\)), raw neuron responses replace the propagated importance scores. Informative neurons are then defined as those with large average response magnitude, whereas redundant neurons are those whose average response is close to zero.

\noindent\textbf{Views.}
This component corresponds to dual-view sample discrimination using informative and redundant neurons. When marked as \(\times_1\), only the informative-neuron view is used; when marked as \(\times_2\), only the redundant-neuron view is used.

\noindent\textbf{DP.}
This component corresponds to the hierarchical monotone selection strategy. When disabled (\(\times\)), neurons from all layers are ranked jointly without enforcing layer-wise allocation.

\noindent\textbf{Results and analysis.}
The full NOVA consistently outperforms variants that remove key components. Introducing hierarchical monotone selection improves most configurations, indicating that within-layer normalization and layer-wise quota allocation help select more stable network-level evidence under cross-layer incomparability. Moreover, the dual-view strategy generally exceeds either single view, supporting our motivation to use redundant neurons as complementary cues and to increase selection diversity for suppressing confirmation bias.
The gains are particularly evident under the 90\% noise setting, where reliable evidence is scarce. The results also show that DP alone cannot recover the full-model performance, confirming that stable neuron importance scores and complementary views are both necessary for robust sample discrimination.

\newcolumntype{C}{>{\centering\arraybackslash}p{0.95cm}}
\begin{table}[tbp]
\centering
\setlength{\tabcolsep}{4.6pt}
\renewcommand{\arraystretch}{1}

\newcommand{\ck}{\textcolor{ckGreen}{\ensuremath{\mbox{\ding{51}}}}}
\newcommand{\x}{\textcolor{xRed}{\ensuremath{\mbox{\ding{55}}}}}
\newcommand{\xone}{\textcolor{xPurple}{\ensuremath{\mbox{\ding{55}}_{1}}}}
\newcommand{\xtwo}{\textcolor{xBrown}{\ensuremath{\mbox{\ding{55}}_{2}}}}

\begin{tabularx}{0.95\linewidth}{C C C B B O O}
\toprule

\rowcolor{HeadG}
\multicolumn{3}{c}{\textbf{Components}} &
\multicolumn{2}{c}{\textbf{CIFAR-10}} &
\multicolumn{2}{c}{\textbf{CIFAR-100}} \\

\rowcolor{HeadG}
\textbf{NNIP} & \textbf{Views} & \textbf{DP} &
\textbf{20\%} & \textbf{90\%} & \textbf{20\%} & \textbf{90\%} \\
\midrule

\rowcolors{1}{RowAlt}{white}

\x     & \xone  & \x   & 95.7 & 94.7 & 76.0 & 59.8 \\
\x     & \xone  & \ck  & 96.1 & 94.9 & 77.9 & 61.2 \\
\x     & \xtwo  & \x   & 96.0 & 94.7 & 76.4 & 60.3 \\
\x     & \xtwo  & \ck  & 96.3 & 94.9 & 78.0 & 61.5 \\
\x     & \ck    & \x   & 96.3 & 94.8 & 77.9 & 61.0 \\
\x     & \ck    & \ck  & 96.4 & 95.0 & 78.2 & 62.4 \\
\ck    & \xone  & \x   & 96.4 & 94.7 & 78.7 & 60.1 \\
\ck    & \xone  & \ck  & 96.5 & 95.2 & 79.2 & 63.9 \\
\ck    & \xtwo  & \x   & 96.4 & 94.8 & 78.9 & 60.4 \\
\ck    & \xtwo  & \ck  & 96.6 & 95.2 & 79.1 & 64.1 \\
\ck    & \ck    & \x   & 96.6 & 94.9 & 79.1 & 61.6 \\
\midrule
\cellcolor{OursG}\ck    & \cellcolor{OursG}\ck    & \cellcolor{OursG}\ck  & \cellcolor{OursG}\textbf{96.8} & \cellcolor{OursG}\textbf{95.5} & \cellcolor{OursG}\textbf{80.5} & \cellcolor{OursG}\textbf{66.0} \\
\bottomrule
\end{tabularx}

\rowcolors{1}{}{}

\caption{Ablation study on CIFAR under 20\% and 90\% symmetric noise.}
\label{ablation_study}
\end{table}

\FloatBarrier

\section{Conclusion}
NOVA captures early-learning signals across layers by extending neuron importance propagation to noisy labels. We derive a conditional upper bound on the estimation error for fixed per-layer budgets. To mitigate confirmation bias, NOVA alternates between informative and redundant views built via hierarchical monotone DP. Across noise settings, we find that even neurons that contribute little to fitting clean patterns offer complementary cues for selecting clean samples.

\bibliography{Su}

\clearpage
\section*{Technical Appendix}
\label{app:technical}
\subsection{Algorithm and Pseudocode}

The overall workflow of NOVA is summarized in Algorithm~\ref{alg:nova}, and the procedures used by its main components are given in Algorithm~\ref{alg:subroutines}. The computational bottleneck is mutual-information estimation. For a dataset with \(N\) samples and an FRL with \(d\) dimensions, we provide two practical variants for reducing this cost.

\noindent\textbf{Confidence-filtered scoring set.}
Modified labels are assigned to all samples because neighborhood voting and clean-set construction use the full dataset. FRL importance is computed only on the high-confidence subset \(\mathcal M\), whose predictions more reliably supervise class separability and label dependence; labels from low-confidence samples could contaminate this estimator, although those samples remain in subsequent sample discrimination.

\noindent\textbf{Variant I (without MI).}
We remove the mutual-information term from the FRL score. On CIFAR-100 with 90\% symmetric noise, this variant reduces accuracy by 0.62 percentage points relative to the full NOVA in the original experiment, while reducing the reported scoring cost to \(O(Kd)\), where \(K\) is the number of selected neurons and \(d\) is the FRL dimension.

\noindent\textbf{Variant II (low-dimensional proxy layer).}
We insert a low-dimensional layer \(f'\) after the FRL. In each epoch, we first train the original network with standard back-propagation, freeze the original network, and train only \(f'\). During NNIP, \(f'\) is used as a proxy for the FRL. With \(\dim(f')=128\), the original experiment reports an accuracy drop of 0.36 percentage points under the same setting.

\begin{algorithm}[tb]
\caption{NOVA: Dual-View Neuron Auditing}
\label{alg:nova}
\begin{algorithmic}[1]
\REQUIRE Dataset \(\mathcal{D}=\{(x_i,\tilde y_i)\}_{i=1}^{N}\); network \(\{f^{(1)},\ldots,f^{(L)}\}\) with FRL \(z=F^{(L)}(x;\theta)\) and head \(g\); epochs \(E\), warm-up epochs \(E_w\), threshold \(\tau\), score weights \((\alpha,\beta)\), neuron budget \(K\), neighbor count \(k_{\mathrm{sim}}\), and numerical-stability constant \(\varepsilon\).
\ENSURE Final selected set \(\mathcal{D}_c\) with refined labels.
\STATE Initialize \(\theta\) and set \(\mathcal{D}_c\leftarrow\mathcal{D}\).
\FOR{\(e=1,\ldots,E\)}
\IF{\(e\le E_w\)}
        \STATE Train for one epoch on \(\mathcal{D}\) using the observed labels \(\tilde y\).
        \STATE \textbf{continue}
\ENDIF
    \STATE Train for one epoch on \(\mathcal{D}_c\) using the labels stored in \(\mathcal{D}_c\).
    \STATE \((\hat y,\mathcal{M})\leftarrow\mathsf{ConfLabel}(\mathcal{D},\theta,\tau)\).
    \STATE \(\hat{\mathbf r}_L\leftarrow\mathsf{FRLScore}(\{F^{(L)}(x_i{;}\theta)\}_{i\in\mathcal{M}},\{\hat y_i\}_{i\in\mathcal{M}},\alpha,\beta)\).
    \STATE \(\{\mathbf r_l\}_{l=1}^{L}\leftarrow\mathsf{NNIP}(\hat{\mathbf r}_L,\{\mathbf W^{(l)}\})\).
    \STATE \(\{\mathbf r'_l\}_{l=1}^{L}\leftarrow\mathsf{LayerNorm}(\{\mathbf r_l\})\).
    \STATE \(S_{\mathrm{inf}}\leftarrow\mathsf{HierMonoDP}(\{\mathbf r'_l\},K,\mathrm{top})\).
    \STATE \(S_{\mathrm{red}}\leftarrow\mathsf{HierMonoDP}(\{\mathbf r'_l\},K,\mathrm{bottom})\).
    \STATE \(\mathcal{D}_c^{\mathrm{inf}}\leftarrow\mathsf{BuildCleanSet}(S_{\mathrm{inf}},\mathcal{D},\hat y,k_{\mathrm{sim}})\).
    \STATE \(\mathcal{D}_c^{\mathrm{red}}\leftarrow\mathsf{BuildCleanSet}(S_{\mathrm{red}},\mathcal{D},\hat y,k_{\mathrm{sim}})\).
    \IF{\(e\) is odd}
        \STATE \(\mathcal{D}_c\leftarrow\mathcal{D}_c^{\mathrm{inf}}\).
    \ELSE
        \STATE \(\mathcal{D}_c\leftarrow\mathcal{D}_c^{\mathrm{red}}\).
    \ENDIF
\ENDFOR
\RETURN \(\mathcal{D}_c\)
\end{algorithmic}
\end{algorithm}

\begin{algorithm}[tb]
\caption{NOVA subroutines}
\label{alg:subroutines}
\begin{algorithmic}[1]
\STATE \textbf{Subroutine} \(\mathsf{ConfLabel}(\mathcal{D},\theta,\tau)\):
\STATE \quad Initialize \(\mathcal{M}\leftarrow\varnothing\).
\FOR{each \((x_i,\tilde y_i)\in\mathcal{D}\)}
    \STATE \quad \(p_i\leftarrow\operatorname{softmax}(g(F^{(L)}(x_i;\theta)))\).
    \IF{\(\max_c p_i(c)\ge\tau\)}
        \STATE \quad \(\hat y_i\leftarrow\arg\max_c p_i(c)\); add \(i\) to \(\mathcal{M}\).
    \ELSE
        \STATE \quad \(\hat y_i\leftarrow\tilde y_i\).
    \ENDIF
\ENDFOR
\STATE \quad \textbf{return} \(\hat y,\mathcal{M}\).
\STATE \textbf{Subroutine} \(\mathsf{FRLScore}(\{z_i\}_{i\in\mathcal{M}},\{\hat y_i\}_{i\in\mathcal{M}},\alpha,\beta)\):
\FOR{each FRL neuron \(t\)}
    \STATE \quad Compute the raw population standard deviation \(\sigma_t\), Fisher-style ratio \(F_t\), and mutual information \(I_t\).
\ENDFOR
\STATE \quad Min--max normalize each component vector and set
\STATE \quad \(\hat{\mathbf r}_L\leftarrow\mathcal N\!\left(\mathcal N(\mathbf F)+\alpha\mathcal N(\mathbf I)+\beta\mathcal N(\boldsymbol\sigma)\right)\).
\STATE \quad \textbf{return} \(\hat{\mathbf r}_L\).
\STATE \textbf{Subroutine} \(\mathsf{NNIP}(\hat{\mathbf r}_L,\{\mathbf W^{(l)}\})\):
\STATE \quad Initialize the final-layer score with \(\mathbf r_L\leftarrow\hat{\mathbf r}_L\), then propagate backward using \(|W|^\top\) for dense layers and transposed convolution with \(|W|\) for convolutional layers.
\STATE \quad At a residual block, add the propagated residual-path and shortcut-path scores; spatially average each resulting channel map.
\STATE \quad \textbf{return} \(\{\mathbf r_l\}_{l=1}^{L}\).
\STATE \textbf{Subroutine} \(\mathsf{LayerNorm}(\{\mathbf r_l\})\):
\FOR{each layer \(l\)}
    \STATE \quad \(m_l\leftarrow\max_u r_{l,u}\); set \(r'_{l,u}\leftarrow r_{l,u}/m_l\).
\ENDFOR
\STATE \quad \textbf{return} \(\{\mathbf r'_l\}_{l=1}^{L}\).
\STATE \textbf{Subroutine} \(\mathsf{HierMonoDP}(\{\mathbf r'_l\},K,\mathrm{mode})\):
\STATE \quad Sort neurons within each layer in descending order for \(\mathrm{mode}=\mathrm{top}\), and ascending order for \(\mathrm{mode}=\mathrm{bottom}\); construct prefix sums.
\STATE \quad For each layer \(l\), let \(P_l(q)\) be the sum of its first \(q\) sorted scores.
\STATE \quad Solve \(\operatorname{opt}_{\{k_l\}}\sum_l P_l(k_l)\) subject to \(0\le k_l\le d_l\), \(k_1\le\cdots\le k_L\), and \(\sum_l k_l=K\).
\STATE \quad Select the first \(k_l^\star\) neurons from every layer and return their union.
\STATE \textbf{Subroutine} \(\mathsf{BuildCleanSet}(S,\mathcal{D},\hat y,k_{\mathrm{sim}})\):
\STATE \quad Initialize \(\mathcal{D}_c^S\leftarrow\varnothing\).
\STATE \quad Compute \(v_i=\mathsf{ActStack}(x_i,S;\theta)\), and find \(\mathcal{N}_i\) by top-\(k_{\mathrm{sim}}\) cosine similarity.
\STATE \quad Set \(y_i^S\leftarrow\arg\max_c |\mathcal{N}_i|^{-1}\sum_{j\in\mathcal{N}_i}\operatorname{onehot}(\hat y_j)_c\).
\STATE \quad Add \((x_i,\hat y_i)\) to \(\mathcal{D}_c^S\) iff \(y_i^S=\hat y_i\); return \(\mathcal{D}_c^S\).
\end{algorithmic}
\end{algorithm}

\noindent\textbf{Architecture-specific propagation.} For a convolution with kernel \(W\), NNIP applies the transposed convolution with the element-wise absolute kernel to the spatial importance map:
\begin{equation}
\mathcal{T}_{W}(R)=\operatorname{ConvTranspose}(R;|W|),
\end{equation}
using the stride and padding of the forward convolution. For a residual block with residual-path kernels \(W_1,W_2\) and output importance \(R_{\mathrm{out}}\), the input importance is
\begin{equation}
\begin{aligned}
R_{\mathrm{in}}={}&\mathcal{T}_{W_1}\!\left(\mathcal{T}_{W_2}(R_{\mathrm{out}})\right)\\
&+\begin{cases}
\mathcal{T}_{W_s}(R_{\mathrm{out}}), & \text{projection shortcut},\\
R_{\mathrm{out}}, & \text{identity shortcut}.
\end{cases}
\end{aligned}
\end{equation}
The importance of a channel is the spatial mean of its propagated map; batch-normalization and activation layers are not assigned separate propagation operators.

For completeness, let \(P_l^m(q)\) be the sum of the first \(q\) scores in layer \(l\), sorted in descending order for \(m=\mathrm{inf}\) and ascending order for \(m=\mathrm{red}\). The DP state \(V_l^m(t,q)\) is the optimum over the first \(l\) layers when \(t\) neurons have been selected in total and \(q\) neurons are selected from layer \(l\). Its boundary condition is
\begin{equation}
V_1^m(t,q)=
\begin{cases}
P_1^m(q), & t=q,\\
-\infty, & t\ne q,\ m=\mathrm{inf},\\
+\infty, & t\ne q,\ m=\mathrm{red},
\end{cases}
\end{equation}
and, for \(l\ge2\), the recurrence is
\begin{equation}
V_l^m(t,q)=P_l^m(q)+\operatorname{opt}_{0\le q'\le q}V_{l-1}^m(t-q,q'),
\end{equation}
where \(\operatorname{opt}\) is \(\max\) for the informative view and \(\min\) for the redundant view; infeasible states retain the corresponding infinite sentinel. The optimal final state is \(\operatorname{opt}_{q}V_L^m(K,q)\), and storing the optimizing \(q'\) at each transition recovers all layer quotas by backtracking.

\subsection{Sensitivity Analysis}

\begin{figure}[tb]
\centering
\includegraphics[width=0.92\columnwidth]{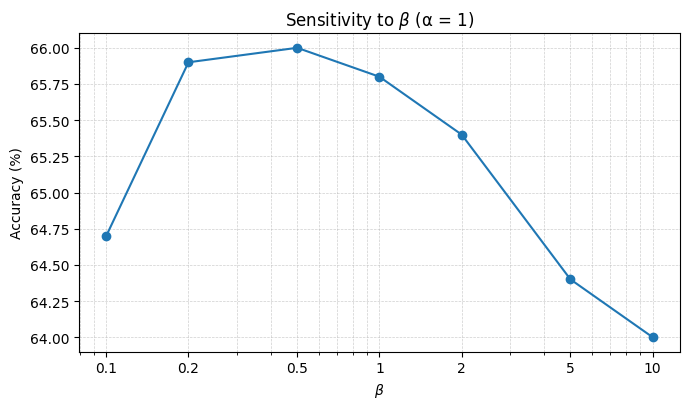}
\caption{Sensitivity of test accuracy to \(\beta\) with \(\alpha=1\) under 90\% symmetric noise on CIFAR-100.}
\label{fig:sensitivity}
\end{figure}

We perform a sensitivity study under 90\% symmetric noise on CIFAR-100 by fixing \(\alpha=1\) and varying \(\beta\in\{0.1,0.2,0.5,1,2,5,10\}\). As shown in Figure~\ref{fig:sensitivity}, the highest accuracy is obtained at \(\beta=0.5\), which is therefore used in the main experiments.

\subsection{Proof of the Propagation Result}

\subsubsection{Setup and Notation}

Let \(\mathcal{D}=\{(x_m,y_m)\}_{m=1}^{N}\) be the full dataset with clean labels \(Y\in\{1,\ldots,C\}\), and let \(X\in\mathbb{R}^{d}\) denote the FRL activation. Given the network posterior \(p_\theta(\cdot\mid X)\) and confidence threshold \(\tau\), define
\begin{equation}
\begin{aligned}
Z&=\mathbf{1}\left\{\max_k p_\theta(k\mid X)\ge\tau\right\},\\
\mathcal{C}&=\{m:Z_m=1\},\qquad N_C=|\mathcal{C}|.
\end{aligned}
\end{equation}
and define the pseudo-label random variable \(\bar Y=\arg\max_k p_\theta(k\mid X)\).

Let \(g(\cdot)\) be the FRL importance scoring function. Consistent with the implementation, the raw Fisher-style class-separability, MI, and population-standard-deviation scores are each min--max normalized, linearly combined with relative weights \((1,\alpha,\beta)\), and then min--max normalized again. Define
\begin{equation}
s^\star=g(\mathcal{D};Y),\qquad
s^{\star C}=g(\mathcal{C};Y),\qquad
\hat s=g(\mathcal{C};\bar Y).
\end{equation}

Let \(W^{(l+1,L)}\) be the NISP propagation matrix from layer \(l\) to the FRL, obtained from the product of absolute inter-layer weights. The clean and estimated propagated importance vectors at layer \(l\) are
\begin{equation}
r_l^\star=(W^{(l+1,L)})^{\top}s^\star,\qquad
\hat r_l=(W^{(l+1,L)})^{\top}\hat s.
\end{equation}
For a fixed layer-wise budget \(N_l\), let \(\operatorname{Top}_{N_l}(\cdot)\) return the indices of the \(N_l\) largest entries. Define
\begin{equation}
S_l^\star=\operatorname{Top}_{N_l}(r_l^\star),\qquad
\hat S_l=\operatorname{Top}_{N_l}(\hat r_l).
\end{equation}

Following the NISP pruning surrogate, define the clean upper bound
\begin{equation}
U_{\mathrm{clean}}(S_l)=C_0\sum_{i\notin S_l}r_{l,i}^\star,
\end{equation}
where \(C_0>0\) is the constant in the Lipschitz-based NISP bound. We also use the induced matrix norm
\begin{equation}
\|A\|_{1\rightarrow1}=\max_j\sum_i|A_{ij}|.
\end{equation}

\subsubsection{Assumptions}

\begin{assumption}[Reliability of confidence-filtered pseudo-labels]
On the high-confidence subset (Z=1), pseudo-labels are approximately class-conditional and have bounded posterior contamination:
\begin{enumerate}
\item[(B1)] \(\bar Y\perp X\mid(Y,Z=1)\).
\item[(B2)] For every class \(c\),
\(\Pr(Y\ne c\mid\bar Y=c,Z=1)\le\varepsilon_\tau\).
\end{enumerate}
\end{assumption}

\begin{assumption}[Bounded FRL features]
For every feature dimension \(f\in\{1,\ldots,d\}\), \(|X_f|\le B\) almost surely.
\end{assumption}

\begin{assumption}[Joint-MMD representativeness]
Let \(P(X,Y)\) be the joint distribution on the full dataset and \(P(X,Y\mid Z=1)\) the distribution on the high-confidence subset. Assume
\begin{equation}
\Delta=\MMD\big(P(X,Y\mid Z=1),P(X,Y)\big)\le\Delta_0,
\end{equation}
where the product kernel is \(k((x,y),(x',y'))=k_x(x,x')\mathbf{1}\{y=y'\}\) and \(k_x\) is bounded. Let \(\mathcal H_k\) be the RKHS induced by \(k\). We additionally assume that the functions \(\mathbf{1}\{y=c\}\), \(x_f\mathbf{1}\{y=c\}\), and \(x_f^2\mathbf{1}\{y=c\}\) belong to \(\mathcal H_k\), with RKHS norms bounded by \(\Lambda_\pi\), \(\Lambda_1\), and \(\Lambda_2\), respectively.
\end{assumption}

\begin{assumption}[Regularity conditions]
For all features \(f\), the following hold:
\begin{enumerate}
\item[(R1)] The full and subset standard deviations satisfy \(\sigma_f\ge\sigma_{\min}\) and \(\sigma_f^C\ge\sigma_{\min}\).
\item[(R2)] The ranges of the raw Fisher, MI, standard-deviation, and combined scores are at least \(\rho_F,\rho_I,\rho_S,\rho_G>0\), respectively.
\item[(R3)] The full and subset class priors satisfy \(\pi_c\ge\pi_{\min}\) and \(\pi_c^C\ge\pi_{\min}\).
\item[(R4)] Every class has nonzero mass in the high-confidence subset: \(\Pr(Y=c\mid Z=1)\ge\pi_{C,\min}>0\).
\end{enumerate}
\end{assumption}

\begin{assumption}[MI representativeness]
There exists \(L_{\mathrm{MI}}>0\) such that for every feature \(f\),
\begin{equation}
\left|I(X_f;Y\mid Z=1)-I(X_f;Y)\right|\le L_{\mathrm{MI}}\Delta.
\end{equation}
\end{assumption}

\begin{assumption}[MI stability under pseudo-labels]
There exists \(L_{\mathrm{MI,noise}}>0\) such that for every feature \(f\),
\begin{equation}
\left|I(X_f;Y\mid Z=1)-I(X_f;\bar Y\mid Z=1)\right|\le L_{\mathrm{MI,noise}}\varepsilon_\tau.
\end{equation}
\end{assumption}

\subsubsection{Key Lemmas}

\begin{lemma}[NISP upper bound]
For any nonnegative final-layer score vector \(s\ge0\), NISP gives
\begin{equation}
\begin{aligned}
&\sum_{m=1}^{N}\left\langle s,\left|G^{(l+1,L)}(x_l^{(m)})
-G^{(l+1,L)}(s_l\odot x_l^{(m)})\right|\right\rangle\\
&\qquad\le C_0\sum_i r_{l,i}(1-s_{l,i}),
\end{aligned}
\end{equation}
where \(r_l=(W^{(l+1,L)})^\top s\).
\end{lemma}

\begin{lemma}[Top-(N) optimality]
Under the constraint of keeping exactly \(N_l\) neurons at layer \(l\), minimizing \(\sum_i r_{l,i}(1-s_{l,i})\) is achieved by selecting \(S_l=\operatorname{Top}_{N_l}(r_l)\).
\end{lemma}

\begin{lemma}[Top-(N) stability]
For any \(r,\hat r\in\mathbb{R}^{d_l}\), let \(S=\operatorname{Top}_{N_l}(r)\) and \(\hat S=\operatorname{Top}_{N_l}(\hat r)\). Then
\begin{equation}
\sum_{i\in S}r_i-\sum_{i\in\hat S}r_i\le2\|r-\hat r\|_1.
\end{equation}
\end{lemma}

\begin{proof}
Decompose the left-hand side as
\begin{align}
\sum_{i\in S}(r_i-\hat r_i)&+\left(\sum_{i\in S}\hat r_i-\sum_{i\in\hat S}\hat r_i\right)
+\sum_{i\in\hat S}(\hat r_i-r_i).
\end{align}
The middle term is nonpositive because \(\hat S\) maximizes the sum of \(\hat r_i\) over all sets of size \(N_l\). The first and third terms are each bounded by \(\|r-\hat r\|_1\).
\end{proof}

\begin{lemma}[Min--max Lipschitz continuity]
Let \(\mathcal{N}(v)=(v-\min(v))/(\max(v)-\min(v))\). If \(\Range(u)\ge\rho\) and \(\Range(v)\ge\rho\), then
\begin{equation}
\|\mathcal{N}(u)-\mathcal{N}(v)\|_1
\le\frac{4d}{\rho}\|u-v\|_\infty
\le\frac{4d}{\rho}\|u-v\|_1.
\end{equation}
\end{lemma}

\begin{proof}
Let \(a=\min(u)\), \(b=\max(u)\), \(c=\min(v)\), and \(d_v=\max(v)\). Since \(|a-c|\le\|u-v\|_\infty\) and \(|(b-a)-(d_v-c)|\le2\|u-v\|_\infty\), the normalized values differ by at most \(4\|u-v\|_\infty/\rho\) in every coordinate. Summing over \(d\) coordinates gives the stated bound.
\end{proof}

\subsubsection{Main Theorem}

\begin{theorem}[Near-optimal pruning under confidence-filtered pseudo-labels]
Under Assumptions 1--6, with probability at least \(1-\delta\) with respect to finite-sample estimation on \(\mathcal{C}\), the set \(\hat S_l=\operatorname{Top}_{N_l}(\hat r_l)\) satisfies
\begin{equation}
\begin{aligned}
U_{\mathrm{clean}}(\hat S_l)
&\le U_{\mathrm{clean}}(S_l^\star)
+2C_0\left\|(W^{(l+1,L)})^\top\right\|_{1\rightarrow1}\\
&\quad\cdot\left(E_{\mathrm{noise}}(\varepsilon_\tau)
+E_{\mathrm{rep}}(\Delta)+E_{\mathrm{est}}(N_C,\delta)\right).
\end{aligned}
\end{equation}
The three error terms are given below.
\end{theorem}

\begin{proof}
By the Top-(N) stability lemma,
\begin{equation}
U_{\mathrm{clean}}(\hat S_l)-U_{\mathrm{clean}}(S_l^\star)
\le2C_0\|r_l^\star-\hat r_l\|_1.
\end{equation}
Since \(r_l^\star-\hat r_l=(W^{(l+1,L)})^\top(s^\star-\hat s)\),
\begin{equation}
\|r_l^\star-\hat r_l\|_1
\le\left\|(W^{(l+1,L)})^\top\right\|_{1\rightarrow1}
\|s^\star-\hat s\|_1.
\end{equation}
Introducing \(s^{\star C}=g(\mathcal{C};Y)\) and applying the triangle inequality gives
\begin{equation}
\|s^\star-\hat s\|_1\le\|s^\star-s^{\star C}\|_1+\|s^{\star C}-\hat s\|_1.
\end{equation}
The first term is controlled by representativeness, and the second by pseudo-label noise and finite-sample estimation. Applying the normalization lemma to the score components gives the stated decomposition.
\end{proof}

\subsubsection{Explicit Error Terms}

\noindent\textbf{Noise term.}
On the high-confidence subset, define
\begin{equation}
\begin{aligned}
\mu^C_{c,f}&=\mathbb{E}[X_f\mid Y=c,Z=1],\\
\hat\mu^C_{c,f}&=\mathbb{E}[X_f\mid\bar Y=c,Z=1].
\end{aligned}
\end{equation}
For the raw Fisher scores,
\begin{equation}
\begin{aligned}
\operatorname{Fisher}_{\mathrm{raw}}^C(f)&=
\frac{\sum_c(\mu^C_{c,f}-\mu_f^C)^2}{(\sigma_f^C)^2+\varepsilon},\\
\widehat{\operatorname{Fisher}}_{\mathrm{raw}}^C(f)&=
\frac{\sum_c(\hat\mu^C_{c,f}-\mu_f^C)^2}{(\sigma_f^C)^2+\varepsilon}.
\end{aligned}
\end{equation}
Assumptions 1, 2, and 4 imply
\begin{equation}
\left|\widehat{\operatorname{Fisher}}_{\mathrm{raw}}^C(f)-\operatorname{Fisher}_{\mathrm{raw}}^C(f)\right|
\le\frac{12CB^2}{\sigma_{\min}^2+\varepsilon}\varepsilon_\tau.
\end{equation}
Thus
\begin{equation}
 \left\|\Delta\operatorname{Fisher}_{\mathrm{raw}}^C\right\|_\infty
 \le\frac{12CB^2}{\sigma_{\min}^2+\varepsilon}\varepsilon_\tau.
\end{equation}
For the MI term, Assumption 6 gives
\begin{equation}
\left\|\Delta\operatorname{MI}_{\mathrm{raw}}^C\right\|_\infty
\le L_{\mathrm{MI,noise}}\varepsilon_\tau.
\end{equation}
Applying the min--max Lipschitz lemma to the component and combined scores yields
\begin{equation}
\begin{aligned}
E_{\mathrm{noise}}(\varepsilon_\tau)\le\frac{16d}{\rho_G}\biggl[
&\frac{1}{\rho_F}\left\|\Delta\operatorname{Fisher}_{\mathrm{raw}}^C\right\|_\infty\\
&+\frac{\alpha}{\rho_I}\left\|\Delta\operatorname{MI}_{\mathrm{raw}}^C\right\|_\infty\biggr].
\end{aligned}
\end{equation}

\noindent\textbf{Representativeness term.}
Let \(\pi_c=\Pr(Y=c)\) and \(\pi_c^C=\Pr(Y=c\mid Z=1)\). Under the joint-MMD assumption, there exist finite constants \(\Lambda_\pi,\Lambda_1,\Lambda_2\), depending on the chosen kernel, such that
\begin{align}
|\pi_c^C-\pi_c|&\le\Lambda_\pi\Delta,\\
\left|\mathbb{E}[X_f\mathbf{1}\{Y=c\}\mid Z=1]-\mathbb{E}[X_f\mathbf{1}\{Y=c\}]\right|&\le\Lambda_1\Delta,\\
\left|\mathbb{E}[X_f^2\mathbf{1}\{Y=c\}\mid Z=1]-\mathbb{E}[X_f^2\mathbf{1}\{Y=c\}]\right|&\le\Lambda_2\Delta.
\end{align}
Consequently, with
\begin{equation}
\Lambda_\mu=\frac{\Lambda_1}{\pi_{\min}}+\frac{B\Lambda_\pi}{\pi_{\min}^2},\qquad
\Lambda_m=\frac{\Lambda_2}{\pi_{\min}}+\frac{B^2\Lambda_\pi}{\pi_{\min}^2},
\end{equation}
the raw score shifts satisfy
\begin{align}
|\Delta\operatorname{Std}_{\mathrm{raw}}(f)|&\le\frac{\Lambda_m+2B\Lambda_\mu}{2\sigma_{\min}}\Delta,\\
|\Delta\operatorname{Fisher}_{\mathrm{raw}}(f)|&\le\frac{8CB\Lambda_\mu}{\sigma_{\min}^2+\varepsilon}\Delta,\\
  \|\Delta\operatorname{MI}_{\mathrm{raw}}\|_\infty&\le L_{\mathrm{MI}}\Delta.
\end{align}
Therefore,
\begin{equation}
\begin{aligned}
E_{\mathrm{rep}}(\Delta)\le\frac{16d}{\rho_G}\biggl[
&\frac{1}{\rho_F}\|\Delta\operatorname{Fisher}_{\mathrm{raw}}\|_\infty\\
 &+\frac{\beta}{\rho_S}\|\Delta\operatorname{Std}_{\mathrm{raw}}\|_\infty\\
 &+\frac{\alpha}{\rho_I}\|\Delta\operatorname{MI}_{\mathrm{raw}}\|_\infty\biggr].
\end{aligned}
\end{equation}

\noindent\textbf{Estimation term.}
Let empirical averages over \(\mathcal{C}\) be denoted by a hat. By Hoeffding's inequality and a union bound, with probability at least \(1-\delta\),
\begin{equation}
\varepsilon_\mu=2B\sqrt{\frac{\log(2d/\delta)}{2N_C}},\qquad
\varepsilon_2=2B^2\sqrt{\frac{\log(2d/\delta)}{2N_C}},
\end{equation}
and, after a union bound over classes and features,
\begin{equation}
\varepsilon_{\mu,c}=2B\sqrt{\frac{\log(2dC/\delta)}{2N_C\pi_{C,\min}}}.
\end{equation}
The standard-deviation and Fisher estimation errors are bounded by
\begin{align}
|\Delta\operatorname{Std}_{\mathrm{est}}(f)|&\le\frac{\varepsilon_2+2B\varepsilon_\mu}{2\sigma_{\min}},\\
|\Delta\operatorname{Fisher}_{\mathrm{est}}(f)|&\le\frac{16CB}{\sigma_{\min}^2+\varepsilon}\varepsilon_{\mu,c}.
\end{align}
Let \(\varepsilon_{\mathrm{MI},\infty}(N_C,\delta)\) denote a uniform finite-sample error bound for the MI estimator over the \(d\) features. Then
\begin{equation}
\|\Delta\operatorname{MI}_{\mathrm{est}}\|_\infty\le\varepsilon_{\mathrm{MI},\infty}(N_C,\delta),
\end{equation}
and
\begin{equation}
\begin{aligned}
E_{\mathrm{est}}(N_C,\delta)\le\frac{16d}{\rho_G}\biggl[
&\frac{1}{\rho_F}\|\Delta\operatorname{Fisher}_{\mathrm{est}}\|_\infty\\
 &+\frac{\beta}{\rho_S}\|\Delta\operatorname{Std}_{\mathrm{est}}\|_\infty\\
 &+\frac{\alpha}{\rho_I}\varepsilon_{\mathrm{MI},\infty}(N_C,\delta)\biggr].
\end{aligned}
\end{equation}

\end{document}